\documentclass{article}
\usepackage{microtype,graphicx,booktabs,float}
\usepackage[hyperfootnotes=false]{hyperref}
\usepackage[preprint]{icml2027}
\hypersetup{pdfsubject={}}
\usepackage{amsmath,amssymb}
\icmltitlerunning{DRDF-Det: A Mixture-of-Experts Architecture for Aerial Object Detection}
\newcommand{\aps}{\ensuremath{\mathrm{AP}_{\mathrm{S}}}}
\newcommand{\apt}{\ensuremath{\mathrm{AP}_{\mathrm{T}}}}
\newcommand{\apf}{\ensuremath{\mathrm{AP}_{50}}}
\newcommand{\apv}{\ensuremath{\mathrm{AP}_{75}}}
\newcommand{\cat}[1]{\left[#1\right]}
\newcommand{\avg}{\operatorname{Avg}_{3\times3}}
\newcommand{\GN}{\operatorname{GN}}
\newcommand{\ds}{\operatorname{DSConv}}
\newcommand{\man}{\operatorname{MANet}}
\newcommand{\dys}{\operatorname{DySample}}
\newcommand{\up}{\operatorname{Up}_{2}}
\renewcommand{\printAffiliationsAndNotice}[1]{%
  \csname icml@noticeprintedtrue\endcsname
  \begingroup\let\thefootnote\relax\footnotetext{\textsuperscript{*}Ji Xu is the corresponding author.}\endgroup}
\icmlsetsymbol{corresponding}{*}
\begin{document}
\twocolumn[
\icmltitle{DRDF-Det: A Mixture-of-Experts Architecture for Aerial Object Detection}
\begin{icmlauthorlist}
\icmlauthor{Boqian Wen}{}\qquad
\icmlauthor{Ji Xu}{corresponding}\\
{\small State Key Laboratory of Public Big Data, Guizhou University, Guiyang, 550025, PR China}\\
{\small \href{mailto:malaodi490@gmail.com}{malaodi490@gmail.com}\qquad
\href{mailto:jixu@gzu.edu.cn}{jixu@gzu.edu.cn}}
\end{icmlauthorlist}
\icmlkeywords{aerial object detection, mixture of experts, spatial depth routing, difference fusion}
\vskip 0.18in
]
\printAffiliationsAndNotice{}

\begin{abstract}
Object scale and density vary across aerial images and within individual scenes, so recognizing different objects requires different amounts of spatial context. Repeated downsampling expands the receptive field but can erase the edges needed to localize small objects precisely. We present DRDF-Det, a new mixture-of-experts (MoE) architecture for small object detection in aerial images. Its experts share a convolutional chain and produce features at different depths. Our detail-gated routing module (DG-MoE) selects and mixes two experts at each location. At the finest detection level, the same routing weights control the contribution of $P_2$ detail, which fuzzy memberships for local contrast and semantic support modulate at each location. Mixed aggregation preserves shallow features, and a cross-scale fusion neck combines feature differences measured before and after routing. DRDF-Det achieves 34.90\% and 46.41\% $\mathrm{mAP}_{50}$ on the VisDrone and AI-TOD validation sets, respectively, exceeding the \mbox{YOLO-Master-N} baseline by 5.18 and 7.81 percentage points.
\end{abstract}

\section{Introduction}
A drone can capture several lanes of traffic or a crowded public square in a single frame, making aerial imagery valuable for traffic monitoring and crowd counting \citep{uavdt,dronecrowd}. At higher altitudes, each object occupies fewer pixels and neighboring instances become harder to separate \citep{drone}. Surrounding activity can help identify an occluded pedestrian, yet distinguishing two people standing side by side can hinge on a narrow gap between them. A detector must therefore decide how much context to use at each location while retaining the fine detail needed to separate instances.

One line of work exploits high-resolution features. Feature pyramids propagate semantics to finer grids through lateral connections \citep{fpn}, and path aggregation shortens the route from fine features to coarse predictions \citep{pan}. QueryDet uses coarse predictions to select regions for high-resolution detection \citep{query}. However, two objects at the same pyramid level can require different amounts of context. The detector still has to choose which depth to read at each location.

A second line of work adapts feature selection to image content. LSKNet spatially weights features from kernels with different receptive fields \citep{lsknet}. YOLO-Master uses global pooling to assign one set of expert weights to all locations \citep{master}. However, downsampling can leave tiny objects with weak feature responses \citep{bian2025}. At stride eight, a 16-pixel-wide object spans just two cells. Even a spatial router cannot directly access edges lost in forming that grid. Passing only the mixture to the pyramid also leaves changes across the routed block implicit.

The same location may require deep features for recognition and shallow features for precise localization. This observation motivates \mbox{\textbf{DRDF-Det}}, a mixture-of-experts (MoE) detector that combines depth routing with difference fusion. Mixed aggregation preserves short paths for shallow features \citep{hyper}. DG-MoE mixes two depths of a shared convolutional chain at each location. At the finest detection level, the same router also controls a detail residual from $P_2$, with fuzzy memberships adjusting its strength locally. Detail remains available even when deeper experts dominate. The neck compares features before and after routing at two resolutions and fuses the differences into the prediction pyramid.

Our contributions are threefold.
\begin{itemize}
\item We design an MoE detector that preserves shallow features through mixed aggregation in the backbone and neck. A cross-scale neck compares the inputs and outputs of the routed blocks and distributes their differences to all three prediction levels.
\item We introduce DG-MoE to couple local expert selection with $P_2$ detail compensation. The image mean of a routing weight sets the overall strength of the residual. Fuzzy memberships for local contrast and semantic support modulate it at each location.
\item DRDF-Det achieves 34.90\% and 46.41\% $\mathrm{mAP}_{50}$ on VisDrone and AI-TOD validation, exceeding the \mbox{YOLO-Master-N} baseline by 5.18 and 7.81 percentage points, respectively.
\end{itemize}

\section{Related Work}
\paragraph{Enhancing tiny object features.}
Object contours and textured pavement can both produce strong local contrast. Separating them calls for selective enhancement. One approach strengthens weak object responses through feature imitation in candidate regions \citep{cfinet} or Gaussian supervision derived from annotated boxes \citep{bian2025}. A complementary approach suppresses clutter. SET combines background smoothing with adversarial perturbations during training to make tiny objects more distinctive \citep{set}. For a detector that reuses shallow features, this distinction matters because amplifying fine detail can also amplify background texture. DRDF-Det preserves shallow features through mixed aggregation and uses deeper semantic cues to guide local enhancement.

\paragraph{Spatially adaptive receptive fields.}
Wider context can disambiguate a weak response but also introduces features from neighboring instances. Spatial adaptation controls this trade-off by varying the neighborhood at each location. LSKNet weights successive large-kernel responses in remote sensing images \citep{lsknet}, while FADC adjusts dilation to local frequency content in semantic segmentation \citep{fadc}. Once two edges fall within one coarse cell, however, changing the neighborhood alone gives no direct access to the original samples. Preserving those samples requires a path from a finer grid.

\paragraph{Routing in visual mixtures of experts.}
Global pooling gives YOLO-Master scene-dependent expert weights shared by crowded and empty regions \citep{master}. At finer granularity, Soft MoE varies each expert's input by mixing tokens \citep{softmoe}, while MoNE allocates computation through nested experts of different widths \citep{mone}. For localization, an important question is whether selecting a deep expert cuts off shallow detail. Binding detail to one expert would close that path wherever the expert is absent. DG-MoE mixes two depths locally but scales the $P_2$ residual using the spatial mean of one expert weight and local fuzzy memberships. Routing selects which outputs to read while all locations execute the same convolutional chain.

\paragraph{Cross-scale fusion and feature differences.}
Learned sampling offsets \citep{dys} and high-resolution image guidance \citep{featup} help place coarse features on a finer grid. Even a well-aligned output, however, leaves implicit where a routed block changed its input. The choice of reference determines what a difference map reveals. SR-TOD compares an image with its reconstruction to highlight tiny objects through reconstruction error \citep{cao}. DRDF-Det compares features entering and leaving the routed block at $P_3$ and $P_4$. Computing differences on each native grid before fusing scales keeps cross-scale interpolation errors out of the comparison.

\section{Method}
\label{sec:method}
\subsection{Overview of DRDF-Det}
In aerial images, recognizing an occluded object may require broad context, yet only a few pixels may separate it from its neighbors. We propose DRDF-Det, a mixture-of-experts detector that adapts context to each location while preserving fine detail for localization.

\begin{figure*}[t]
\centering
\includegraphics[width=\textwidth]{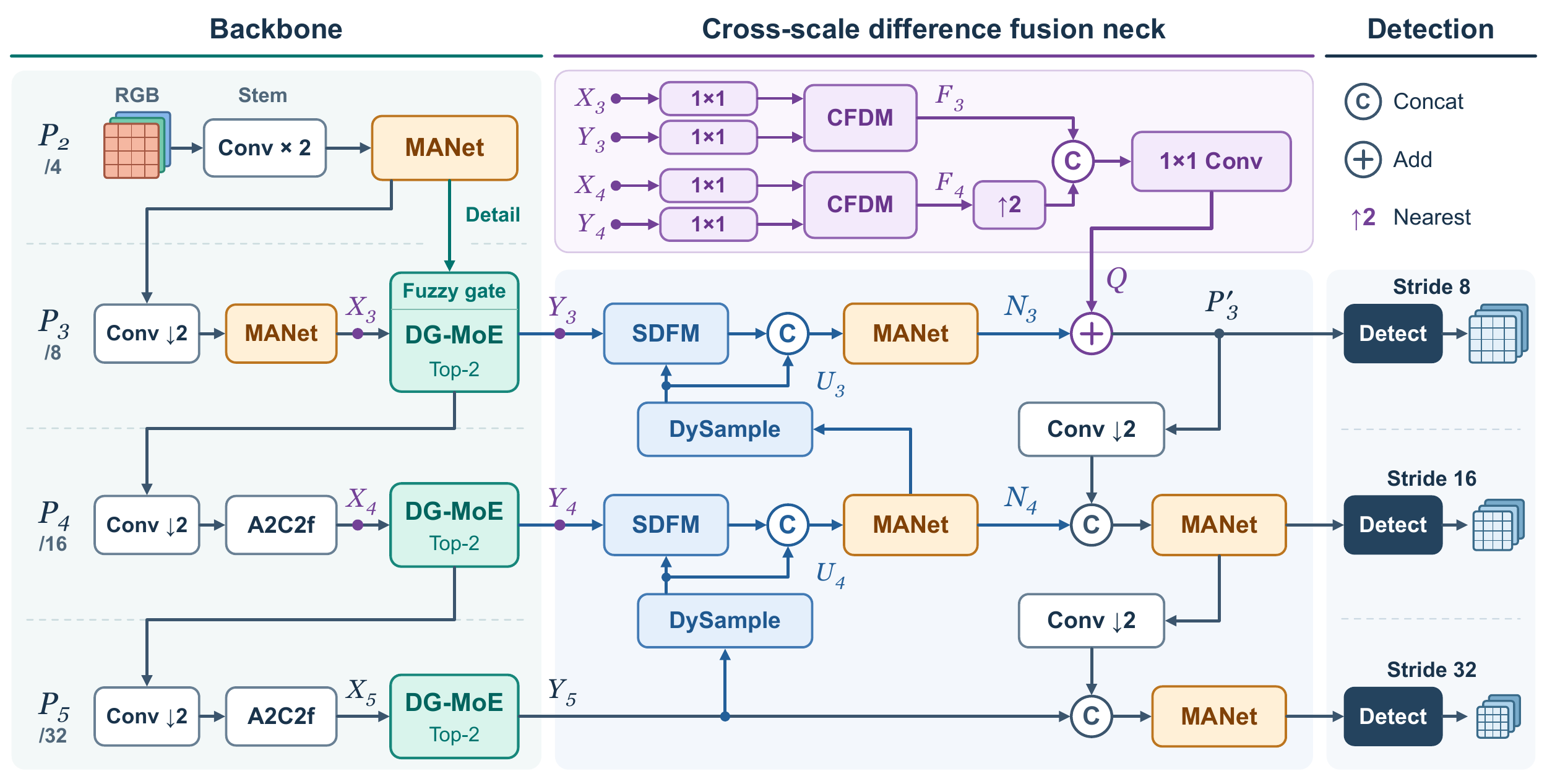}
\caption{Overview of DRDF-Det. MANet aggregates features in the backbone and neck. DG-MoE routes at three scales and uses fuzzy gating to inject $P_2$ detail at $P_3$. Purple dots identify the inputs $X_i$ and outputs $Y_i$ used by the difference path. The residual $Q$ augments $N_3$ before bottom-up aggregation and prediction at three scales.}
\label{fig:model}
\end{figure*}

Figure~\ref{fig:model} shows the architecture. Let $P_i$ denote the feature level at stride $2^i$. The backbone aggregates multiple branches at $P_2$ and $P_3$. At $P_3$ through $P_5$, DG-MoE maps $X_i$ to $Y_i$. All three outputs feed the neck, and $Y_3$ and $Y_4$ also feed the next backbone stage. At $P_3$, a fuzzy gate also modulates the contribution of $P_2$ detail to the expert mixture. The neck aggregates the routed features along one path and the differences across each routed block along another. Their combined features propagate up the pyramid to predict classes and boxes at strides 8, 16 and 32.

\subsection{Multi-Branch Feature Aggregation with MANet}
Successive convolutions enlarge the receptive field but can blur the slight contrast between cells on opposite sides of a small object boundary. To preserve this contrast during feature extraction and scale fusion, we use mixed aggregation blocks (MANet) from Hyper-YOLO \citep{hyper} at the two early backbone stages and all four fusion sites in the neck.

A pointwise convolution maps the input $Z$ to two equal channel groups $U=[U_a,U_b]$. We retain both groups and apply successive bottlenecks $B_j=b_j(B_{j-1})$ starting from $B_0=U_b$. In parallel, a pointwise projection $\phi_p$ mixes channels of $U$, and a local branch $L$ extracts texture with a $3\times3$ depthwise convolution between two pointwise convolutions. We concatenate along channels and project the result,
\begin{equation}
 \man(Z)=\phi_o\big(\cat{\phi_p(U),L(U),U_a,B_0,\ldots,B_n}\big).
 \label{eq:manet}
\end{equation}
Mixing $B_0$ with its transformations combines local contours and context. At $P_2$, one path downsamples these features to form $X_3$ and another provides the original samples to DG-MoE.

\subsection{DG-MoE: Depth Routing with Fuzzy Detail Gating}
\label{sec:routing}
Image-level routing cannot adapt to differences in crowding within a scene. Even where occlusion favors deeper features, localization may still require shallow detail. DG-MoE selects depths locally and uses the spatial mean of one routing weight to modulate detail from $P_2$.

\paragraph{Spatial routing over shared depths.}
After squeeze-and-excitation recalibration \citep{se}, we split $X_i$ evenly along channels into a static branch $S_i$ and a dynamic branch $H_i$. The static branch extracts local features with a depthwise separable convolution. The dynamic branch defines four experts at successive depths of a shared convolutional chain,
\begin{equation}
 E_{-1}=H_i,\qquad E_k=f_k(E_{k-1}),\quad k=0,\ldots,3.
 \label{eq:depths}
\end{equation}
where each $f_k$ is a $3\times3$ depthwise separable convolution at $P_3$ and a standard $3\times3$ convolution at $P_4$ and $P_5$. The four receptive fields span 3, 5, 7 and 9 cells per side on $H_i$. Deeper experts reuse all preceding transformations.

Two pointwise convolutions separated by a SiLU activation map $H_i(p)$ to four logits at location $p$. Applying softmax gives $q(p)$. With $I(p)$ indexing its two largest entries, the normalized weights and mixture are
\begin{align}
 w_k(p)&=\frac{\mathbf{1}\{k\in I(p)\}\,q_k(p)}
                  {\sum_{j\in I(p)}q_j(p)}, \label{eq:weights}\\
 M_i(p)&=\sum_{k=0}^{3}w_k(p)E_k(p). \label{eq:mixture}
\end{align}
Top-2 selects outputs locally. All four convolutions run on the full grid.

\paragraph{Routing-guided detail compensation.}
\label{sec:gate}
At $P_3$, adding detail $D(p)$ to the second expert output $E_1(p)$ would contribute $w_1(p)D(p)$ to Equation~\eqref{eq:mixture}. This contribution vanishes wherever the router omits $E_1$, a decision it makes before seeing the $P_2$ patch. We use the mean of $w_1$ over the full image grid $\Omega$ to scale the residual and adjust its gain locally.

After a $3\times3$ depthwise convolution on $P_2$, we pack each $2\times2$ patch into channels. A pointwise projection maps the samples $T_{c,r}(p)$, indexed by channel $c$ and subposition $r$, to $D$ of the same shape as $M_3$. The projection can thus distinguish edges of different orientations even when the patch means coincide.

\paragraph{Fuzzy gating by contrast and semantic support.}
Repeated texture can have as much variance as an object boundary. To detect contrast that stands out locally, we compare patch variance averaged over $C$ channels with its neighborhood mean. This gives detail membership $\mu_d$. We estimate semantic support $\mu_s$ from $X_3$,
\begin{equation}
 \begin{aligned}
 v(p)&=\tfrac{1}{C}\sum_{c=1}^{C}\operatorname{Var}_{r}\big(T_{c,r}(p)\big),\\
 \mu_d&=\frac{v}{v+\avg(v)+10^{-6}},\\
 \mu_s&=\sigma\big(\avg(\phi_s(X_3))\big).
 \end{aligned}
 \label{eq:memberships}
\end{equation}
where $\phi_s$ projects to one channel, $\sigma$ is the sigmoid function, and averages exclude samples outside the grid. Uniformly high variance gives $\mu_d\approx 1/2$. We use the product as a fuzzy conjunction, so a large gain requires both locally distinctive detail and strong semantic support. The detail residual is
\begin{equation}
 \begin{aligned}
 \bar w_1&=\tfrac{1}{|\Omega|}\sum_{p\in\Omega} w_1(p),\\
 g(p)&=1+\tfrac12\mu_d(p)\mu_s(p),\\
 \Delta(p)&=\alpha\,\bar w_1\,g(p)D(p).
 \end{aligned}
 \label{eq:correction}
\end{equation}
We initialize the learned scalar $\alpha$ to zero. The local gain $g$ varies continuously within $[1,1.5]$. When $\bar w_1>0$, a location can receive detail even if $w_1(p)=0$. Setting $\Delta_3=\Delta$ and $\Delta_4=\Delta_5=0$, we add the residual after mixing, concatenate with the static branch, and apply pointwise projection and group normalization,
\begin{equation}
 Y_i=X_i+\GN\!\left(\phi_i\big(\cat{\ds(S_i),M_i+\Delta_i}\big)\right).
 \label{eq:out}
\end{equation}
This preserves the depth candidates while passing detail to the neck and deeper stages.

\subsection{Cross-Scale Difference Fusion}
\label{sec:neck}
Similar responses in $Y_i$ can arise when DG-MoE preserves a strong response or amplifies a weak one. To distinguish these cases, a parallel path compares $Y_i$ with $X_i$ while the main path aggregates semantics across scales.

\paragraph{Top-down semantic fusion.}
To align coarse context with fine boundaries, we start with $N_5=Y_5$ and use DySample \citep{dys} to learn offsets for bilinear sampling, giving $U_i=\dys(N_{i+1})$ for $i=4,3$. The superficial detail fusion module (SDFM) \citep{sdf} aligns and recalibrates the channels of $U_i$ and $Y_i$ to give $A$ and $B$. Let $Z$ be a pointwise projection of their concatenation. A local branch $\ell$ and a globally pooled branch $h$ determine the fusion weights,
\begin{equation}
 \begin{aligned}
 W_i&=\sigma\big(\ell(Z)\odot h(Z)\big),\\
 N_i&=\man\big(\cat{U_i,W_i\odot A+(1-W_i)\odot B}\big).
 \end{aligned}
 \label{eq:main}
\end{equation}
The direct path from $U_i$ preserves access to coarse context even where the blend favors finer features.

\paragraph{Differences on the native grids.}
To keep resampling artifacts out of the differences, we compare features on the native grids of $P_3$ and $P_4$. Independent channel compression and pointwise projections give $\tilde X_i$ and $\tilde Y_i$. Adapting the Collaborative Feature Difference Module (CFDM) from change detection \citep{cf}, we compute
\begin{equation}
 \begin{aligned}
 R_i&=|\tilde X_i-\tilde Y_i|,\qquad J_i=\phi\big(\cat{\tilde X_i,\tilde Y_i}\big),\\
 A_i&=a_{\mathrm{sp}}(R_i)\odot a_{\mathrm{ch}}(J_i),\\
 F_i&=\psi_i\big(\cat{A_i\odot R_i,A_i\odot J_i}\big).
 \end{aligned}
 \label{eq:pair}
\end{equation}
The magnitude $R_i$ is invariant to exchanging the two inputs. The ordered pair in $J_i$ lets the network distinguish an increase from a decrease. We derive spatial attention from $R_i$ by applying parallel kernels of widths 3, 5 and 7 to the channel mean and maximum. Channel attention applies a shared two-layer network to global average and max pools of $J_i$. Each attention sums its branch outputs before a sigmoid. The resulting product $A_i$ weights both features, which $\psi_i$ fuses with a $3\times3$ convolution, batch normalization and ReLU.

\paragraph{Cross-scale residual fusion.}
$F_3$ locates changes on the fine grid, while $F_4$ places them in a wider context. We upsample $F_4$ twofold by nearest-neighbor interpolation and project the concatenated features to form a residual at the finest detection level,
\begin{equation}
 Q=\phi_q\big(\cat{F_3,\up(F_4)}\big),\qquad P'_3=N_3+Q.
 \label{eq:final}
\end{equation}
The finest head predicts directly from $P'_3$. Successive downsampling and MANet fusion with $N_4$ and then $Y_5$ carry the same residual information to both coarser heads.

\section{Experiments}
\label{sec:exp}

\begin{figure*}[!t]
\centering
\includegraphics[width=\textwidth]{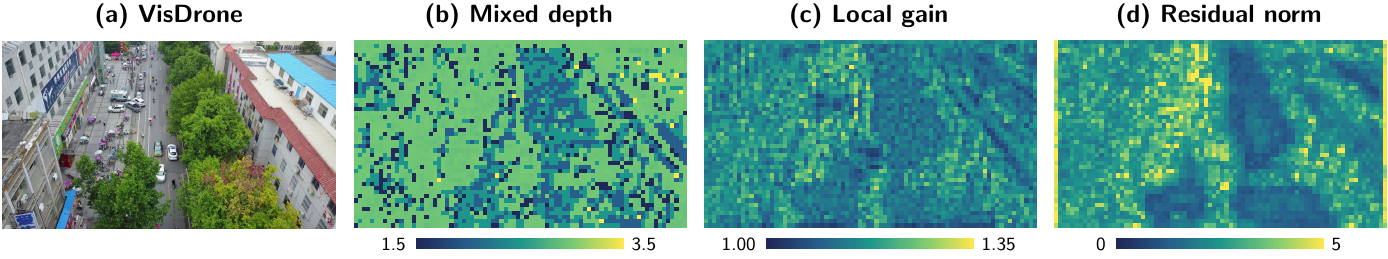}
\caption{Spatial variation in the first VisDrone validation frame in filename order. We plot weighted depth $\sum_{k=0}^{3}(k+1)w_k(p)$, local gain $g(p)$ and residual norm $\|Q(p)\|_2$ at stride eight, excluding padding. The residual responds strongly along the road, whereas the gate also responds to building textures. Each map has its own color scale.}
\label{fig:maps}
\end{figure*}

\subsection{Experimental Setup}
We compare DRDF-Det with YOLO-Master-N \citep{master} on the validation sets of VisDrone \citep{drone,vis} and AI-TOD \citep{aitod}. VisDrone covers crowded scenes across scales, whereas AI-TOD focuses on tiny objects.

\begin{table}[H]
\centering
\caption{Datasets and training settings. The last column gives the maximum number of training epochs.}
\label{tab:data}
\small
\setlength{\tabcolsep}{2pt}
\begin{tabular*}{\columnwidth}{@{\extracolsep{\fill}}lrrrr@{}}
\toprule
Dataset & Train & Val & Classes & Epochs\\
\midrule
VisDrone & 6,467 & 548 & 10 & 200\\
AI-TOD & 11,214 & 2,804 & 8 & 600\\
\midrule
Input &\multicolumn{4}{l@{}}{$640\times640$, batch size 128, FP32}\\
Optimizer &\multicolumn{4}{l@{}}{SGD, momentum 0.937, initial LR 0.01}\\
Augmentation &\multicolumn{4}{l@{}}{Mosaic, translation, scaling, HSV jitter}\\
\bottomrule
\end{tabular*}
\end{table}

\paragraph{Training protocol.}
We train each model from scratch on two NVIDIA A40 GPUs with seed 42 (Table~\ref{tab:data}). All VisDrone runs, including the ablations, use a fixed 200-epoch schedule. On AI-TOD, training lasts up to 600 epochs with early stopping after 50 epochs without improvement in validation AP. YOLO-Master-N stops at epoch 534 and DRDF-Det completes all 600 epochs. Their highest validation AP occurs at epochs 484 and 592, respectively. All metrics for a model come from the same selected checkpoint.

\paragraph{Evaluation.}
We report AP averaged over IoU thresholds from 0.50 to 0.95 in steps of 0.05 \citep{coco}. $\mathrm{AP}_{50}$ and $\mathrm{AP}_{75}$ denote mean AP across classes at the indicated IoU. On VisDrone, we evaluate the best checkpoints with a score threshold of 0.001, an NMS IoU threshold of 0.7 and up to 500 detections per image. For a box of area $s^2$ in the original image, $\mathrm{AP}_{\mathrm S}$ and $\mathrm{AP}_{\mathrm T}$ cover $s<32$ and $s<16$ pixels, respectively. On AI-TOD, the validation procedure retains up to 300 detections per image. We compute all gains before rounding to two decimals.

\subsection{Comparison with YOLO-Master-N}
\begin{table}[H]
\centering
\caption{Detection accuracy on the two validation sets (\%).}
\label{tab:main}
\small
\setlength{\tabcolsep}{2pt}
\begin{tabular*}{\columnwidth}{@{\extracolsep{\fill}}lrrrr@{}}
\toprule
&\multicolumn{2}{c}{VisDrone}&\multicolumn{2}{c}{AI-TOD}\\
\cmidrule(lr){2-3}\cmidrule(l){4-5}
Detector & AP & \apf & AP & \apf\\
\midrule
YOLO-Master-N & 15.94 & 29.72 & 16.53 & 38.59\\
\textbf{DRDF-Det} & \textbf{19.07} & \textbf{34.90} & \textbf{20.11} & \textbf{46.41}\\
\bottomrule
\end{tabular*}
\end{table}
On VisDrone, DRDF-Det improves \apf{} by 5.18 points and AP by 3.13 points (Table~\ref{tab:main}). The gain persists at a stricter localization threshold, with \apv{} increasing from 14.95 to 18.59.

On AI-TOD, DRDF-Det reaches 46.41 \apf{} and 20.11 AP, improving on YOLO-Master-N by 7.81 and 3.59 points, respectively. The gain in \apf{} is larger on AI-TOD, where tiny objects predominate.

\begin{table*}[!t]
\centering
\caption{Component ablations on VisDrone. DG-MoE includes depth routing and fuzzy detail gating. The last two rows distinguish the semantic path (DySample and SDFM) from the additional cross-scale difference path.}
\label{tab:abl}
\small
\setlength{\tabcolsep}{2.5pt}
\begin{tabular*}{\textwidth}{@{\extracolsep{\fill}}lccccrrrrrr@{}}
\toprule
& & & \multicolumn{2}{c}{Neck} & & \multicolumn{5}{c}{VisDrone validation (\%)}\\
\cmidrule(lr){4-5}\cmidrule(l){7-11}
Configuration & MANet & DG-MoE & Main & Difference & Params (M) & AP & \apf & \apv & \aps & \apt\\
\midrule
YOLO-Master-N & & & & &3.420&15.94&29.72&14.95&8.14&3.26\\
MANet & $\checkmark$ & & & &3.678&17.83&32.95&16.82&9.33&3.51\\
MANet $+$ DG-MoE & $\checkmark$ & $\checkmark$ & & &3.506&18.32&33.75&17.58&9.60&3.88\\
DRDF-Det w/o difference & $\checkmark$ & $\checkmark$ & $\checkmark$ & &3.730&18.88&34.24&18.32&10.05&\textbf{4.38}\\
\textbf{DRDF-Det} & $\checkmark$ & $\checkmark$ & $\checkmark$ & $\checkmark$ &3.753&\textbf{19.07}&\textbf{34.90}&\textbf{18.59}&\textbf{10.17}&4.30\\
\bottomrule
\end{tabular*}
\end{table*}

\begin{figure*}[!t]
\centering
\includegraphics[width=\textwidth]{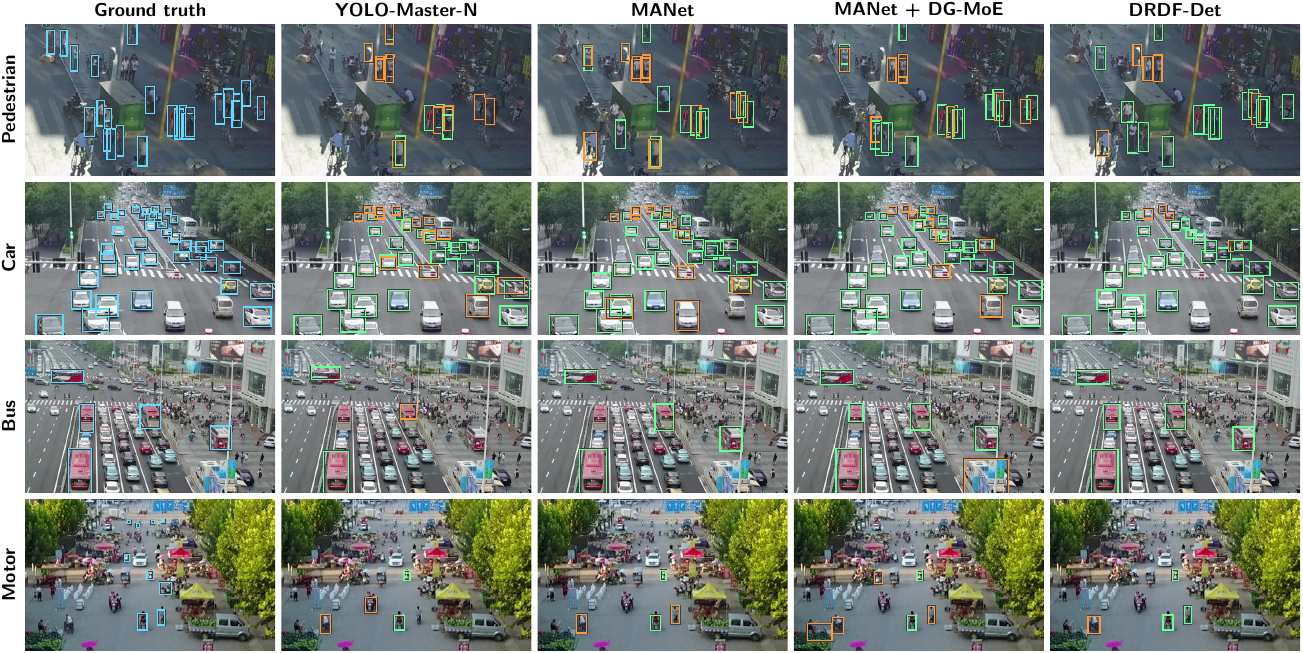}
\caption{Detection examples on VisDrone \citep{drone}. Each row shows the same crop for one category for the first three configurations and the full model in Table~\ref{tab:abl}. Cyan denotes ground truth. Green and orange denote matched and unmatched predictions, respectively, at a score threshold of 0.25 and a matching IoU of 0.50.}
\label{fig:comparison}
\end{figure*}

\subsection{Ablation Studies}
\paragraph{Mixed aggregation.}
Table~\ref{tab:abl} isolates the contributions of the three architectural components on VisDrone. With image-level routing and a nearest-neighbor concatenation neck, using MANet at two early backbone stages and four fusion sites raises AP from 15.94 to 17.83. \aps{} increases by 1.19 points, while \apt{} rises by 0.26 points.

\paragraph{Depth routing with fuzzy detail gating.}
With MANet and the neck fixed, DG-MoE selects expert depths at each location and adjusts the contribution of $P_2$ detail through fuzzy memberships. Together these operations raise \apf{} from 32.95 to 33.75 and \apt{} from 3.51 to 3.88. The parameter count falls from 3.678M to 3.506M.

\paragraph{Cross-scale difference fusion.}
With MANet and DG-MoE fixed, the full neck improves AP from 18.32 to 19.07. The last two rows of Table~\ref{tab:abl} separate the effects of its two paths. The semantic path with DySample and SDFM adds 0.56 AP. Fusing differences measured across the routed blocks adds another 0.19 AP and 0.66 \apf{}. The residual improves \aps{} from 10.05 to 10.17, while \apt{} changes from 4.38 to 4.30.

\subsection{Qualitative Analysis}
\paragraph{Spatial routing.}
The weighted depth in Figure~\ref{fig:maps} varies within a single scene. To measure this variation, we find the most frequent pair of selected depths in each image and compute the fraction of valid locations choosing another pair. Averaged over the VisDrone validation set, these fractions are 51.03\%, 67.11\% and 52.46\% at $P_3$, $P_4$ and $P_5$, respectively. We exclude grid cells centered in padded regions. The residual also responds to road markings, suggesting that the differences capture changes in background features as well as object boundaries.

\paragraph{Detection examples.}
Figure~\ref{fig:comparison} illustrates distinct effects in crowded scenes. At the intersection, DRDF-Det separates pedestrians standing side by side near the curb, matching 15 of 24 annotations compared with 6 for YOLO-Master-N. Both models match 26 cars on the multilane road, but the number of unmatched predictions falls from 14 to 4. DRDF-Det detects all five buses in the third row. In the market scene it matches only three of nine motorcycles, and all four configurations miss most distant motorcycles.

\section{Conclusion}
We presented DRDF-Det, a mixture-of-experts detector for aerial imagery. Mixed aggregation preserves shallow features, DG-MoE combines local depth selection with fuzzy-gated detail from $P_2$, and the neck fuses feature differences across scales. DRDF-Det improves $\mathrm{mAP}_{50}$ over YOLO-Master-N by 5.18 points on VisDrone and 7.81 points on AI-TOD. Preserving boundaries for objects smaller than 16 pixels remains an open challenge.

\section*{Impact Statement}
Detecting small objects in aerial images can help locate people during search and rescue or count vehicles for transport planning. The same capability can facilitate surveillance without consent. Small-object recall remains low, so an empty prediction cannot establish that an area is clear. Deployment in search operations calls for human review of missed regions and independent checks under local flight conditions. Limiting image retention and restricting access to raw footage can reduce privacy risks.

\end{document}